%% file: main.tex
\documentclass[10pt,twocolumn,letterpaper]{article}

\newif\ifcvpr
\usepackage{preprint}
\usepackage[breaklinks,colorlinks,allcolors=linkblue]{hyperref}
\usepackage{xstring}
\usepackage{svg}

\AtBeginDocument{%
    \crefname{figure}{Fig.}{Figs.}
    \Crefname{figure}{Figure}{Figures}
    
    \crefname{table}{Table}{Tables}
    \Crefname{table}{Table}{Tables}
    
    \crefname{equation}{Eq.}{Eqs.}
    \Crefname{equation}{Equation}{Equations}
    
    \crefname{section}{Sec.}{Secs.}
    \Crefname{section}{Section}{Sections}
    
    \crefname{subsection}{Sec.}{Secs.}
    \Crefname{subsection}{Section}{Sections}
    
    \crefname{algorithm}{Alg.}{Algs.}
    \Crefname{algorithm}{Algorithm}{Algorithms}

    \crefname{suppsection}{Suppl.}{Suppls.}
    \Crefname{suppsection}{Suppl.}{Suppls.}
    
    \crefformat{suppsection}
        {Suppl.#2\StrGobbleLeft{#1}{1}#3}
    \Crefformat{suppsection}
        {Suppl.#2\StrGobbleLeft{#1}{1}#3}
    
    \crefrangeformat{suppsection}
        {Suppl.#3\StrGobbleLeft{#1}{1}#4--#5\StrGobbleLeft{#2}{1}#6}
    \Crefrangeformat{suppsection}
        {Suppl.#3\StrGobbleLeft{#1}{1}#4--#5\StrGobbleLeft{#2}{1}#6}
}

\usepackage{titlecaps}
\Addlcwords{a an the and but or nor for so yet
            as at by in of on to up via with from
            into onto over per than vs}

\usepackage{xcolor}

\newif\ifshowrevisions
\showrevisionsfalse       %

\definecolor{revZsj}{HTML}{A12668}
\definecolor{revGf}{HTML}{1B6B45}
\definecolor{revWlj}{HTML}{005A9C} %
\definecolor{revQyh}{HTML}{A64B00} %
\definecolor{revDrx}{HTML}{FF7F50} %
\definecolor{revZjc}{HTML}{6542A6} %

\usepackage{verbatim} %

\newcommand{\revision}[2]{%
  \ifshowrevisions
    {\color{#1}#2}%
  \else
    #2%
  \fi
}
\usepackage{booktabs}
\usepackage{graphicx}
\usepackage{placeins}

\newcommand{\thetitle}{Action from a Reference Image}
\title{\thetitle}

\newcommand{\JouleBrian}{RefWAM\xspace}

\newcommand{\dataName}{JouleClaw}

\newcommand{\dataHours}{340.95 }
\newcommand{\dataTraj}{38,232}

\newcommand{\flex}{temporally elastic buffer\xspace}
\newcommand{\flexo}{temporally elastic observation\xspace}

\newcommand{\flext}{elastic time interval\xspace}
\newcommand{\progrm}{remaining progress fraction\xspace}

\newcommand{\goalState}{goal-state information\xspace}
\newcommand{\decomp}{sub-goal decomposition\xspace}
\newcommand{\bmrp}{bridged Markov renewal process\xspace}

\newcommand{\actionTrend}{stage action trend\xspace}
\newcommand{\stageat}{stage action trend\xspace}
\newcommand{\tvat}{time-varying action trend\xspace}

\newcommand{\qwenmd}{Qwen-Image-2.1\xspace}
\newcommand{\wanmd}{Wan2.2-Fun-5B-InP\xspace}

\newcommand{\md}{\textbf{RefWAM}\xspace} %

\newcommand{\cm}[1]{}

\input{preamble}

\usepackage[capitalize]{cleveref}

\author{%
Yuhan Qi$^{1,2,*}$ \quad
Chiacheng Chang$^{1,3,*}$ \quad
Shijie Zhang$^{1,*,\dagger}$ \quad
Ruoxi Du$^{1,*}$ \\[2pt]
Kairui Zhou$^{1}$ \quad
Haoze Jiang$^{1,3}$ \quad
Fei Gao$^{1}$ \quad
Yifan Zhang$^{1}$ \\[2pt]
Qiang Cheng$^{1,4}$ \quad
Qigong Sun$^{1}$ \quad
Lanjun Wang$^{5,\dagger}$ \\[6pt]
{\small $^{1}$Joule Leap \qquad $^{2}$Peking University} \\
{\small $^{3}$Xi'an University of Electronic Science and Technology} \\
{\small $^{4}$China University of Mining Technology - Xuzhou} \\
{\small $^{5}$Tianjin University} \\[4pt]
{\footnotesize $^{*}$Equal contribution. \qquad
               $^{\dagger}$Co-corresponding authors.}%
}

\begin{document}
\maketitle
\input{sec/0_abstract}

\input{sec/1_intro}

\input{sec/2_related_work}
\input{sec/4_method}

\input{sec/5_experiment}

\input{sec/conclusion}

\FloatBarrier
{
    \small
    \bibliographystyle{unsrtnat}
    \bibliography{main}
}

\end{document}

%% file: preamble.tex
\newcommand{\lhat}[1]{\widehat{#1}{}} %
\DeclareMathOperator{\gv}{\,|\,} %
\DeclareMathOperator{\PP}{\mathbb{P}}
\DeclareMathOperator{\EE}{\mathbb{E}}
\DeclareMathOperator{\at}{\mathcal{A}}
\DeclareMathOperator{\Cov}{Cov}

\DeclareMathOperator{\NM}{\mathcal{N}}
\DeclareMathOperator{\enc}{Enc}
\DeclareMathOperator{\dec}{Dec}
\DeclareMathOperator{\qw}{Qwen_{DiT}}
\DeclareMathOperator{\lora}{LoRA}
\DeclareMathOperator{\Ls}{\mathcal{L}}
\newcommand{\norm}[1]{\left\|#1\right\|}

%% file: sec/0_abstract.tex
\begin{abstract}
\ifcvpr
\else
        Natural language alone is often insufficient to precisely specify
    embodied tasks, especially operations such as excavation that
    lack well-defined target objects.
    To address this limitation, we employ reference images as a
    versatile prompting modality for specifying spatial regions,
    objects, and semantic categories.
    We present \JouleBrian{}, a WAM-based framework that translates
    reference images into executable actions.
    Through \flex{} and \actionTrend{}, the framework integrates
    an image-editing model with a world-action model (WAM), while
    \goalState{} tracks task progress and informs subsequent planning.
    To facilitate systematic evaluation of language-underspecified
    tasks, we build two customized construction machinery platforms,
    equipped with dedicated sandbox environments and data-collection
    systems, and introduce \dataName{}.
    Covering five construction operations, \dataName{} contains
    \dataTraj{} trajectories amounting to \dataHours{} hours of data.
    Extensive experiments on \dataName{}, RoboCasa365, and LIBERO-Plus
    show that our framework achieves higher task success rates and
    greater robustness than the evaluated VLA and WAM baselines,
    with the most pronounced improvements on tasks that cannot be
    adequately specified through language alone.
\fi
\end{abstract}

%% file: sec/1_intro.tex
\section{\titlecap{introduction}}

\label{sec:intro}

\begin{figure*}[t]
    \centering
    \includegraphics[width=0.95\textwidth]{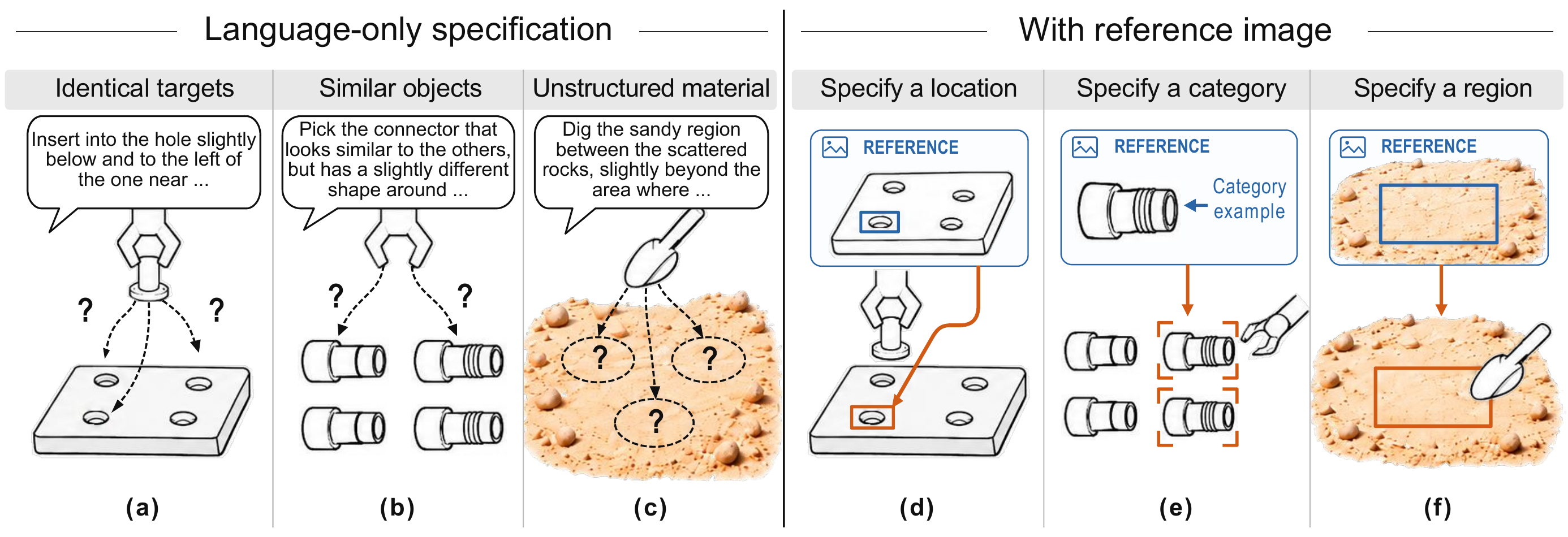}
    \caption{Limitations of language-only task specification and complementary visual references.
    (a) Identical holes leave the insertion location ambiguous.
    (b) Similar objects are difficult to distinguish verbally.
    (c) Unstructured materials make excavation regions difficult to specify.
    Dashed lines in (a)-(c) indicate candidate targets or regions.
    Visual references specify (d) a target location, (e) a category through an exemplar, and (f) an excavation region.
    In (e), the exemplar identifies the category, not necessarily the instance to manipulate.}
    \label{fig:intro_pic}
\end{figure*} %

An important capability of embodied intelligence models is to understand and follow human intent. %
Building on the remarkable success of large language models (LLMs), LLM-based embodied models have demonstrated a strong ability to interpret the intent behind human instructions and guide robots toward language-specified goals~\cite{nvidia2025groot,pmlr-v305-black25a}. %
Recent world action models (WAMs) draw on visual dynamics learned by pretrained video generators to jointly predict future observations and actions~\cite{zhou2026zerowam,yuan2026fast,wang2026openwam}. By capturing the spatiotemporal details of physical interactions, WAMs such as DreamZero~\cite{dreamzero} generalize better to novel environments.

Yet these models still rely on natural language prompts to convey task intent, but language alone cannot cover all practical scenarios. 
As illustrated in Fig.~\ref{fig:intro_pic}(a), in an assembly task, multiple visually indistinguishable holes may accommodate the same bolt, making an instruction such as ``\textit{insert the bolt into the hole}'' insufficient to uniquely identify the intended target. Furthermore, materials (e.g. sand, soil, fragmented ore, etc.) often lack discrete object identities and well-defined boundaries, making it difficult to specify the intended operation region through plain language.

To resolve issues like those in Fig.\ref{fig:intro_pic}(a-c), this study investigates guiding robot actions through visual prompting.
Existing methods based on WAMs present several different forms of visual prompts.  One line of work uses images depicting the desired final state of a task. For example, V-JEPA 2-AC~\cite{vjepa2} uses a sequence of image subgoals to guide actions, each specifying the endpoint of an action segment. Act2Goal~\cite{zhou2026act2goal} simplifies task specification by requiring only a single final-state goal image. 
However, suitable goal images are difficult to obtain because we only can retrieve them after the task execution.
These studies~\cite{zhou2026act2goal,vjepa2} retrieve theses goal images from the dataset (i.e. the final states of successful trajectories), which is impractical to acquire in the real-world deployment.

Another line of work employs object-centric spatial prompts, such as MaskWAM~\cite{yu2026maskwam} which uses target-object masks as spatial prompts, and AR-WAM~\cite{jiang2026arwam} which uses target bounding boxes as prompts. These prompts explicitly localize the objects of interest in the current scene. 
However, these methods constrain manipulation targets to specific object instances with well-defined spatial boundaries explicitly localized through masks or bounding boxes, limiting their applicability to a broader range of tasks.
For example, they struggle to handle non-discrete materials with ambiguous boundaries like soil in Fig.~\ref{fig:intro_pic}(c).
Another limitation is the time needed to mask small, densely packed objects (e.g., many tiny resistors arranged on a circuit board).

In this work, we introduce \textbf{\textit{reference image}} prompt as a flexible form to specify tasks for WAMs. A reference image specifies what the robot interacts with or where it acts through visual cues, such as target locations, operation regions, object exemplars, and visual attributes, as illustrated in Fig.~\ref{fig:intro_pic}(d-f). Unlike goal images, it does not necessarily depict the desired final state, nor does it require explicit spatial alignment with the current observation.
To leverage this visual prompt, a straightforward approach is to use a pretrained image editing model to translate the reference image and observation into a scene-adapted goal image and pass it to a goal-conditioned WAM for action generation.

However, such approach leaves three aspects of execution unspecified. 
First, the goal image depicts the desired visual state but does not explicitly specify the motion trends needed for execution, such as approaching or moving away from a target. 
Second, as the goal image is generated which may not accurately reflect the intended goal, strictly following it may cause the action to deviate from the task objective.
Third, the current observation lacks information about previously completed operations, making it difficult for the planner to determine the next operation. For example, in repeated excavation tasks, visually similar observations may correspond to different task stages, requiring the planner to decide whether to continue digging, switch regions, or terminate the task based on execution history.

To address these limitations, we propose \JouleBrian, a reference-to-action framework that augments goal-state conditioning with \actionTrend{} and task-progress feedback. Given a reference image, the current observation, and task-progress memory, the planner uses a pretrained image editing model to jointly produce a goal-state latent and an action-trend latent. The goal-state latent describes the desired visual state in the current scene, while the action-trend latent provides explicit dynamic conditioning for action generation. Together, they guide execution through both the intended visual goal and the action trend toward it. Conditioned on both latents, the execution module jointly predicts video, actions, and task progress. Predicted progress is fed back to the planner to update subsequent plans. Moreover, an \flex{} provides tolerance for minor discrepancies in the generated goal. Specifically, it follows an initial segment with regular sampling intervals and adaptively adjusts the sampling intervals of the remaining prediction window.

Our key contributions can be summarized as follows:
\begin{itemize}
    \item We introduce reference images as a flexible form of visual prompting for WAMs. These images convey diverse information to the model through visual cues, specifying what the robot interacts with or where it acts.
    \item We propose \JouleBrian, a reference-to-action framework that bridges reference-image understanding and robot execution through goal-state and \actionTrend{}. Task-progress feedback guides subsequent planning, while an \flex{} accommodates discrepancies in generated goals.
    \item To address the limited coverage of tasks that cannot be adequately specified with language alone in existing datasets, we construct \dataName, an embodied dataset using two construction machinery platforms.
    The dataset comprises \dataTraj{} trajectories across five tasks, totaling \dataHours{} hours for training and validation.
    \item We evaluate \JouleBrian \ on \dataName, RoboCasa, and LIBERO. Our method consistently outperforms VLA and WAM baseline models, demonstrating the potential of reference images as visual prompts.
\end{itemize}

%% file: sec/2_related_work.tex
\section{Related Work}

\label{sec:related_work}

\subsection{World Action Models}
World action models leverage learned visual dynamics to couple robot control with future state prediction. DreamZero~\cite{dreamzero} builds upon a pretrained video diffusion model to jointly generate future observations and actions. Fast-WAM~\cite{yuan2026fast} investigates the role of future prediction and demonstrates that video-action co-training remains effective without explicit video generation during inference. OpenWAM~\cite{wang2026openwam} systematically studies the interaction between visual dynamics modeling and action learning. We extend WAMs to reference-to-action generation.

\subsection{Visual Prompting for WAM}
Visual prompting provides an alternative to language-based task specification. Goal-conditioned methods, such as V-JEPA 2-AC~\cite{vjepa2} and Act2Goal~\cite{zhou2026act2goal}, use goal images to guide robotic planning and execution. Object-centric methods, including MaskWAM~\cite{yu2026maskwam} and AR-WAM~\cite{jiang2026arwam}, employ target masks and bounding boxes, respectively, to provide explicit spatial guidance. Zero-WAM~\cite{zhou2026zerowam} further explores task specification through human demonstration videos. Unlike these approaches, our framework uses a single reference image to express diverse task intents, including target regions, object categories, and visual attributes, without requiring a scene-matched goal image or spatial annotations aligned with the current observation.

%% file: sec/4_method.tex
\section{Methodology}

\begin{figure*}[!t]
\centering
\includegraphics[width=1.0\linewidth]{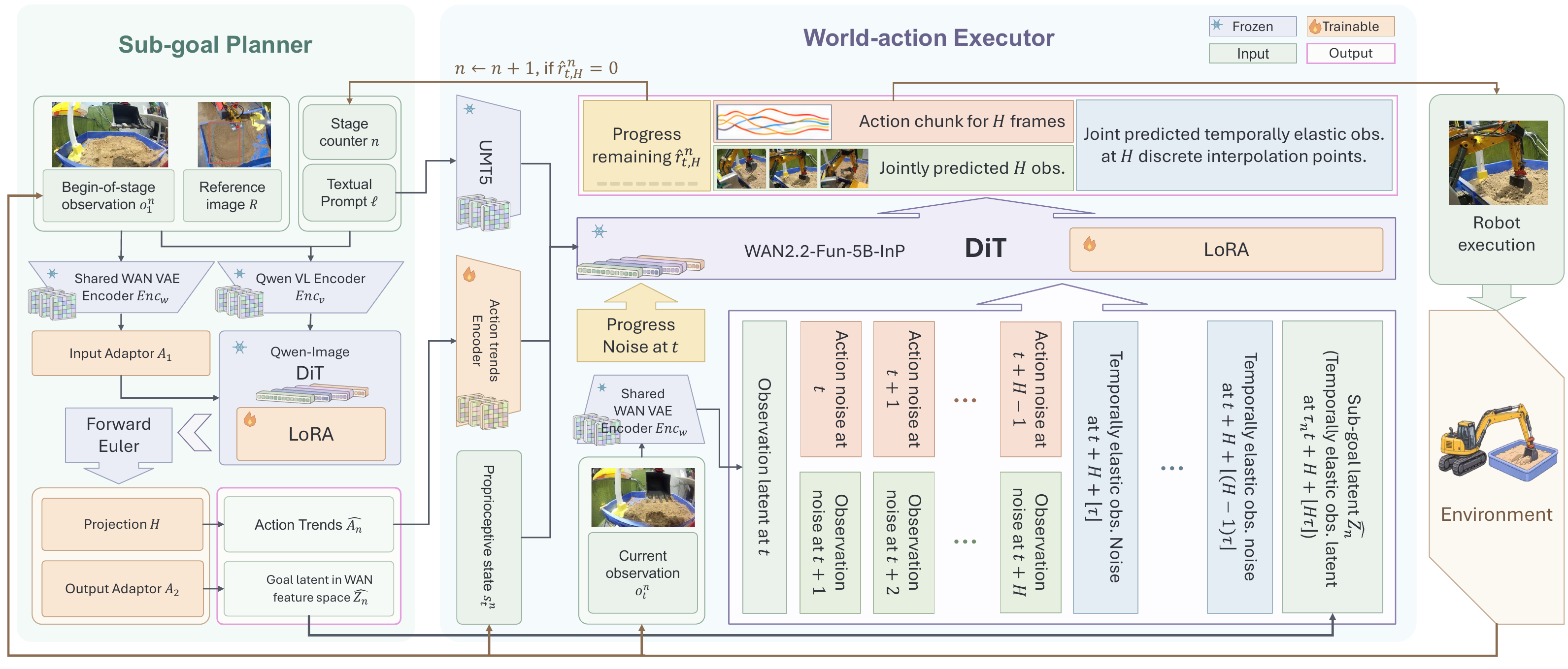}
\caption{ \JouleBrian Framework.}
\label{fig:framework}
\end{figure*}
\label{sec:method}
\begingroup

\subsection{Overview}
\label{sec:framework}

To handle a task $TK=(R,\ell)$ described by some reference images $R$ (\cref{sec:intro}) and the natural language prompt $\ell$, we introduce our \md framework. Following the \textit{\decomp} (\cref{sec:decomp}), we suppose the decision process for a task can be divided into several stages, each with a \textit{sub-goal} and an \textit{\stageat}. Inspired by the \textit{\bmrp} (\cref{sec:decomp}), our \JouleBrian framework is designed to consist of a \textit{sub-goal planner} $P$ (\cref{sec:planner}) and a \textit{world-action executor} $E$ (\cref{sec:action}). These two components are initially pretrained separately, and then integrated and jointly post-trained (\cref{sec:training}). In general, \JouleBrian (\cref{fig:framework}) works in the following 3 steps:
\begin{enumerate}
    \item At the beginning of stage-$n$, given the observation $o_1^n$, \goalState $n$, and the task description $TK$, the planner $P$ predicts the latent of the next sub-goal and the \stageat, $(\lhat Z_n,\lhat \at_n)=P(o_1^n,TK\,;\,n)$;
    \item At frame $t$ in stage-$n$, given the estimate $(\lhat Z_n,\lhat \at_n)$, the language prompt $\ell$, the current observation $o_t^n$, and the proprioceptive state $s_t^n$, the world-action executor $E$ jointly predicts the followings as $E(\lhat Z_n,\lhat\at_n,\ell,o_t^n,s_t^n)$:
    \begin{itemize}
        \item the action chunk $\{a_{t+i}^n\}_{i=0}^{H-1}$,
        \item the time-aligned observations $\{\hat o_{t+i}^n\}_{i=1}^H$,
        \item the \textit{\flex} $\{\hat o_{t+H+\lfloor k\tau\rfloor}^n\}_{k=1}^H$ with \textit{\flext} $\tau$ (\cref{sec:action}), 
        \item the \progrm $\hat r_{t,H}^n$ (\cref{sec:action});
    \end{itemize}
    \item The executor repeats step 2 until $\hat r_{t,H}^n$ reaches zero. Then, the current stage is considered complete, triggering a transition to the next stage ($n\leftarrow n+1$) and a return to Step 1, where the planner $P$ generates a new sub-goal.
\end{enumerate}

\subsection{Preliminaries}
\label{sec:subgoal}

In this part, we formally define the sub-goal sequence of a decision process, derive the \decomp and \bmrp, and introduce the \stageat. Together, these concepts provide the theoretical motivation for our proposed model.

\subsubsection{\titlecap{notations}}
Consider a decision process associated with a task $TK$:
$$
DP=(z_0,a_0,z_1,a_1,\cdots,z_{T-1},a_{T-1},z_T),
$$
where $z_t$ and $a_t$ denote the state and action at time $t$ respectively. In our setting, $z_t=(o_t,s_t)$ is the observation and proprioceptive state at time $t$.

For an increasing time sequence $0=\tau_0<\tau_1<\cdots<\tau_N=T$, where $\tau_n$ might be a random variable, we call the time period $[\tau_{n-1},\tau_n)$ \textit{stage $n$} and abbreviate $(\cdot)_{\tau_{n-1}+t-1}$  as $(\cdot)_t^n$. We then define the final state $G_n$, segment duration $T_n$, and the bridge $B_n$ for stage $n$ by
$$
\begin{aligned}
G_0&=z_0,~G_n=z_{\tau_n}=z_1^{n+1},~T_n=\tau_n-\tau_{n-1},\\
B_n&=(a_1^n,z_2^n,a_2^n,\cdots,z_{T_n}^n,a_{T_n}^n).
\end{aligned}
$$
The complete history up to $\tau_n$ is defined as
$$
\mathcal{H}_n:=
(G_0,B_1,T_1,G_1,B_2,T_2,G_2,\cdots,B_n,T_n,G_n).
$$

\subsubsection{\titlecap{sub-goal segmentation}}
We call $(G_0,G_1,\cdots,G_N)$ a \textit{sub-goal segmentation} if the following two properties hold.

\begin{itemize}
    \item (A1: \textit{Conditional Markov process}) There exists a stage-dependent transition kernel $p_n$
    such that
    $$
    \PP(G_{n}=g'\gv \mathcal H_{n-1},TK)=p_n(g'\gv G_{n-1},TK).
    $$

    \item (A2: \textit{Conditional independent bridge}) There exists a stage-dependent transition kernel $q_n$ such that, 
    $$
    \begin{aligned}
    &\PP(B_n=b,T_n=t\gv \mathcal{H}_{n-1},G_n=g',TK)\\
    &\qquad =q_n(b,t\gv G_{n-1},g',TK).
    \end{aligned}
    $$
\end{itemize}

For intuition of these axioms, consider a human performing a task. Although decisions during execution may generally depend on the preceding history, reaching an intermediate objective often provides a natural point at which the task can be paused and resumed later, or handed over to another person, who can then proceed toward the next sub-goal, guided by the overall task objective, without knowing the full execution history. This intuition suggests that achieving a sub-goal establishes a state that contains sufficient information for subsequent planning, making the preceding history largely irrelevant to future decisions and the execution of the subsequent stage conditionally independent.

This intuition is consistent with our axioms: (A1) captures the sufficiency of the current sub-goal and the task description for subsequent planning, and (A2) characterizes the conditional independence of the intermediate execution given the consecutive sub-goals.

\subsubsection{\titlecap{\decomp and \bmrp}}
\label{sec:decomp}
 By (A1), (A2), and the chain rule of conditional probability, it follows that the joint distribution of a complete trajectory has a \textit{sub-goal decomposition} as
$$
\begin{aligned}
    &\PP(z_0,a_0,z_1,a_1,\cdots,z_{T-1},a_{T-1},z_T\gv TK)\\
    =&\PP(G_0,B_1,T_1,G_1,B_2,T_2,G_2,\cdots,B_N,T_N,G_N\gv TK)\\
    =&\mu(G_0\gv TK)\prod_{n=1}^{N}\Big(p_n(G_n\gv G_{n-1},TK)\\
    &\qquad\qquad\qquad\cdot q_n(B_n,T_n\gv G_{n-1},G_n,TK)\Big)
\end{aligned}
$$
Therefore, we can construct a hierarchical generative model as follows to reconstruct the trajectory distribution:

We first sample $G_0$ from a given initial distribution $\mu(\cdot\gv TK)$. Then, for each stage $n$, the high-level model samples the next sub-goal $G_n$ from $p_n(\cdot\gv G_{n-1}, TK)$. Next, the low-level model samples the duration and the bridge $(B_n,T_n)$ from $ q_n(\cdot,\cdot\gv G_{n-1},G_n,TK)$. 
We name the resulting hierarchical generative model as a \textit{\bmrp (BMRP)}. Following the sub-goal decomposition, any decision process admitting a sub-goal segmentation satisfying (A1) and (A2) can be represented exactly by a Bridged Markov Renewal Process.

\subsubsection{\titlecap{\stageat}} 
\label{sec:stageat}
Let $J\sim U\{\tau_{n-1},\cdots,\tau_n-1\}$ be a uniformly sampled time index within the bridge. Ignoring boundary effects, let
$$
\begin{array}{ll}
    \mu_n=\EE(X_J),&\Sigma_n=\Cov(X_J),\\
    \delta_n=\EE(X_{J+1}-X_J),&D_n=\Cov(X_{J+1}-X_J),\\
    L_n=\Cov(X_{J+1},X_J),&
\end{array}
$$
we define the \textit{\stageat} as
$$
\at_n:=(\mu_n,\Sigma_n,\delta_n,D_n,L_n).
$$
This statistic is the expectation of what we called the \textit{\tvat} and can uniquely determine a specific reference model. Therefore, it provides a prior to the action sequence. See \cref{sec:proof} for these concepts and the proof.

Using the stage action trend, we can define two modified transition kernels  $\tilde{p}_n,\tilde{q}_n$, such that
$$
\begin{aligned}
&\tilde{p}_n(g',\at_n\gv g,TK)=p_n(g'\gv g,TK)\PP(\at_n\gv g,g',TK)\\
&q_n(b,t\gv g,g',TK)=\\
&\qquad\qquad\int\tilde{q}_n(b,t\gv \at_n,g,g',TK)\PP(\mathrm{d}\at_n\gv g,g',TK).
\end{aligned}
$$
By integrating the product of $\tilde{p}_n$ and $\tilde{q}_n$ over $\mathcal{A}_n$, we can again recover the joint distribution of the entire path. Under the reference model (\cref{sec:proof}), the conditional distribution of $\at_n$ given $g$, $g'$, and $TK$ is a Dirac measure, reducing the integration to evaluation of the product.

\subsection{Framework}
Following the \textit{\bmrp} and the property of \textit{\stageat}, we propose to separate our model into two parts, approximating $\tilde{p}_n$ and $\tilde{q}_n$, respectively.
Following \textit{\bmrp} and the property of \textit{\stageat}, we split our model into two parts approximating $\tilde{p}_n$ and $\tilde{q}_n$, respectively.

\subsubsection{\titlecap{Sub-goal Planner}}
\label{sec:planner}
Given the initial observation $G_{n-1}=o_1^n$ of stage $n$ and the task $TK=(\ell,R)$, the sub-goal planner $P(\,\cdot\,;\,n)$ approximates $\tilde{p}_n$, predicting the latent $Z_n$ of the sub-goal $G_n$ and the action trend $\mathcal{A}_n$ in stage $n$:
$$
(\lhat Z_n,\lhat \at_n)=P(o_1^n,TK;n).
$$

As mentioned in \ref{sec:intro}, to accommodate an extensive variety of reference images, incorporating their guidance into the sub-goal determination and enabling a generalized referencing, we leverage a pretrained image editing model as the backbone of our planner. Specifically, we adapt \textbf{\qwenmd} \cite{qwen2026image21}, altering the image encoder and adding an input adapter $A_1$, an output adapter $A_2$, a projection head $\Pi$, and a $\lora$ to its DiT. The model can be written as
$$
\begin{aligned}
    &I=\enc_{V}(\ell,R,o_1^n),\qquad E=A_1(\enc_{W}(R,o_1^n)),\\
    &(D_Z,D_A)=\qw(\lora,I,E,\xi),\quad\xi\sim\NM(0,\mathbf{I}),\\
    &\lhat Z_n=A_2(D_Z),\qquad \lhat\at_n=\Pi(D_A),
\end{aligned}
$$
where $\enc_{V}$ is the original Qwen-VL feature encoder, $\enc_{W}$ is the VAE encoder of the \textbf{\wanmd} \cite{wan22fun5binp}, which is shared with the world-action executor (\cref{sec:action}), and $\qw$ refers to the DiT of \qwenmd. Here, $(D_Z,D_A)$ denotes the denoise result through integration.

\subsubsection{\titlecap{World-action Executor}}
\label{sec:action}
Given the observation $o_t^n$, the proprioceptive state $s_t^n$, the sub-goal latent $Z_n$ and the \stageat $\at_n$, our world-action executor $E$ approximates the modified kernel $\tilde{q}_n$. Instead of directly generating the entire bridge, it jointly predicts a chunk of $H$ paired actions $\lhat A_{n,t}^{H}=\{a_{t+i}^n\}_{i=0}^{H-1}$ and observations $\lhat{OD}_{n,t}^H=\{\hat o_{t+i}^n\}_{i=1}^H$. Unlike DreamZero \cite{dreamzero}, our model additionally jointly predicts an $\hat r_{t,H}^n$ to estimate the remaining progress fraction $\max\left(0,\frac{T_n-t-H}{T_n-t}\right)$, and an \textit{\flex},
$$
\lhat{OE}_{n,t}^H=\left(\hat o_{t+H+\lfloor\tau\rfloor}^n,\hat o_{t+H+\lfloor2\tau\rfloor}^n,\ldots,\hat o_{t+H+\lfloor H\tau\rfloor}^n\right),
$$
which contains $H$ predicted \textit{\flexo} extended beyond the chunk horizon toward the current sub-goal. Here, the \textit{\flext} $\tau:=\frac{T_n-t-H}{H}$ adaptively determines the temporal spacing of future observations by uniformly partitioning the remaining duration of current stage. This \textit{\flex} can be interpreted as an approximate sample from the remaining bridge. By influencing the joint distribution, it implicitly constrains the reachability of the target outcome from the generated action-observation chunk, improving task performance. In summary, we formulate the executor as
$$
\left(\lhat A_{n,t}^{H},\lhat{OD}_{n,t}^H,\lhat{OE}_{n,t}^H,\hat r_{t,H}^n\right)=E\left(Z_n,\at_n,l,o_t^n,s_t^n\right).
$$ 
Since our executor is designed to predict the intermediate observations conditioned on the current and target observations, we adopt the \textbf{\wanmd} \cite{wan22fun5binp} as our backbone, which meets our inpainting requirement. We modify the executor by adding LoRA to its DiT and injecting the action trend into the DiT blocks via an action trend embedding and pre-block Adaptive Layer Normalization (AdaLN). The remaining inputs are processed through the backbone in their original manner. All outputs are generated using flow matching. More details, including the attention design, can be found at \cref{sec:model_details}. 

\subsection{\titlecap{Loss and Training}}
\label{sec:training}
In the following part, we use $X^\star$ to indicate that $X$ is frozen in the process, if $X$ is a function, or all the parameters used to compute $X$ are frozen, if $X$ is an output value. To evaluate the distance between two given operators $A$ and $B$, we define the image and mixed loss functionals $\Ls^I$ and $\Ls^M$ by
$$
\begin{aligned}
&\Ls^I(A,B,\dec,t)(X)=\EE\norm{\dec(A(X))-\dec(B(X))}_1\\
&\qquad\qquad\qquad+t\cdot\mathrm{LPIPS}(\dec(A(X)),\dec(B(X)),\\
&\Ls^M(A,B,\dec,t,f)(X,s)=\EE\norm{A(X)-B(X)}_2^2\\
&\qquad\qquad\qquad\qquad+f(s)\Ls^I(A,B,\dec,t)(X),
\end{aligned}
$$
where $\mathrm{LPIPS}$ is defined following \citet{zhang2018lpips}, the loss gate hyperparameter $t$ is a scalar, and \(f\) is a scalar function of the training step $s$.\cm{ In the actual training process, we use the clipped linear function $f(s)=\max\left(0,\min\left(1,\frac{s-200}{100}\right)\right)$.}

\paragraph{Sub-Goal Planner.} The planner is trained in 3 stages:

\textit{Stage 1: Input Adapter Training.} We first align the output space of \cm{the composition }$A_1\circ\enc_W$ to the latent space of the original Qwen VAE\cm{, i.e. the input space of $\qw$}. Denoting $\enc_Q$ and $\dec_Q$ as the Qwen VAE encoder and decoder, and $X_I=(R,o_1^n)$, we minimize
$$
\Ls_s(A_1)=\Ls^M(A_1\circ\enc^\star_W,\enc_Q^\star,\dec_Q^\star,t,f)(X_I,s).
$$

\textit{Stage 2: Output Adapter Training.} We approximate the joint adapter $A_2\circ A_1$ as an AE on the latent space of $\enc_W$ by minimizing the mixed loss
$$
\Ls_s(A_2)=\Ls^M(A_2\circ A_1^\star,\mathrm{Id},\dec_W^\star,t,f)(\enc_W^\star(G_n),s).
$$

\textit{Stage 3: LoRA and Head Training.} Finally, we jointly train the LoRA and the projection head $\Pi$ with all other parameter frozen and with the loss
$$
\begin{aligned}
    &\Ls_{\mathrm{DiT}}=\Ls_{FM}+\EE\norm{\lhat{\at}_n-\at_n}_2^2\\
    &\qquad+0.5\EE\norm{\dec_W^\star(\lhat Z_n)-\dec_W^\star(\enc_W^\star(G_n))}_1.
\end{aligned}
$$
Here, $\Ls_{FM}$ is the flow matching loss on the vector field.

\paragraph{World-action executor.} Since all outputs are generated using flow matching, we only update the LoRA and the action trend embedding with the joint flow matching loss on the vector field:
$$
\Ls_{E}=\Ls_{FM}^{\text{action}}+\Ls_{FM}^{\text{aligned}}+\Ls_{FM}^{\text{elastic}}+\Ls_{FM}^{\text{progress}}
$$

\paragraph{Joint training.} Since we substitute the sub-goal latent and action trend input of the executor with the estimate predicted by the planner, we perform joint post-training to alleviate the disruption from the estimation error by minimizing 
$$
\Ls=\Ls_{\text{DiT}}+\Ls_{FM}^{\text{action}}.
$$
During joint training, we freeze \JouleBrian{} except for the LoRA parameters and projection head $\Pi$ of $\qw$.
\endgroup

%% file: sec/5_experiment.tex
\section{Experiment Setup}
\subsection{Real-World Benchmark}

We construct \dataName{}, an embodied dataset and benchmark
for evaluating construction equipment operations under
underspecified language instructions. Further details are provided in
\cref{sec:detail_data}.

\subsubsection{Collection Setup \& Task Design}

\begin{figure}[!htbp]
    \centering
    \includegraphics[width=1\linewidth]{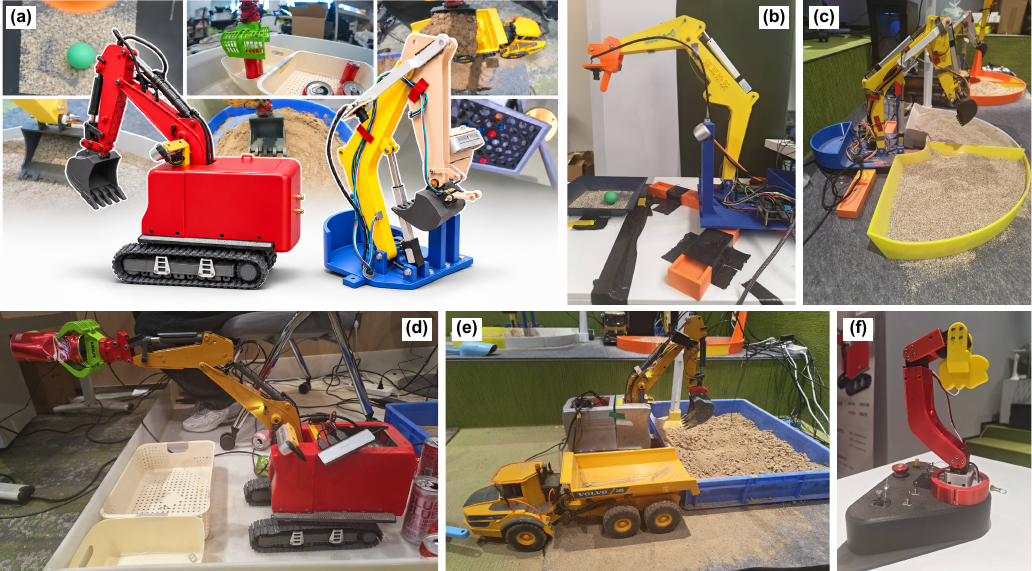}
    \caption{
Hardware and data collection setup for \dataName{}.
(a) Excavator (left) and backhoe arm (right).
(b--e) Sandbox setups for different tasks.
(f) Teleoperation device.
}
\label{fig:hardware}
\end{figure}

We develop two custom experimental platforms: a 1:18-scale
metal excavator (\cref{fig:hardware}~(a, left)) and a
lead-screw-driven 4-DoF backhoe arm
(\cref{fig:hardware}~(a, right)).
The excavator supports grapple and bucket end effectors,
while the backhoe arm supports a digging bucket and a breaker.
The backhoe arm and sandbox setups are built from 3D-printed
parts and readily available components.
All code, datasets, 3D-printable design files, bills of materials, and assembly instructions will be open-sourced upon acceptance.
Both platforms provide RealSense RGB-D and end-effector views,
and overhead cameras capture the full sandbox workspace.
Demonstrations on both platforms are collected using our
custom-designed teleoperation device
(\cref{fig:hardware}f).

\begin{figure}[!htbp]
    \centering
    \includegraphics[width=1\linewidth]{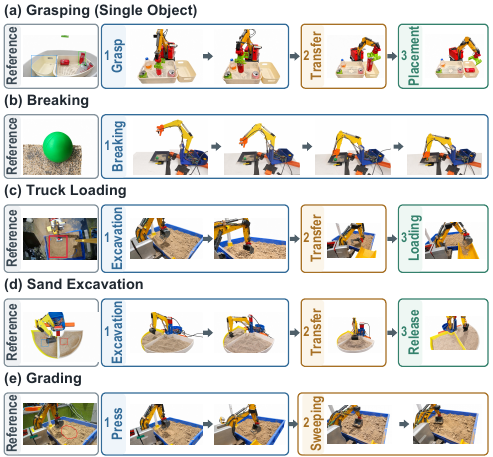}
    \caption{
Task stages and visual references for \dataName{}.
Representative observations illustrate the execution stages
of the five task categories, alongside the reference images
specifying their targets or desired outcomes.
}
\label{fig:task_stages}
\end{figure}
The benchmark covers five task categories across four sandbox
setups.
\Cref{fig:task_stages} illustrates their execution stages
and the reference images used to specify the manipulation goals.
\textit{Grasping} uses the excavator's grapple to pick up a
designated beverage can and place it in a basket.
\textit{Breaking} uses the backhoe arm's breaker to press onto
a designated target.
The excavator's bucket performs three sand manipulation tasks.
\textit{Truck Loading} transfers sand from a designated area
into a truck bed.
\textit{SandExcavation} moves sand between designated areas.
\textit{Grading} consists of two stages, \textit{press} and
\textit{sweeping}.
The bucket presses its back against the sand, then translates across the surface to flatten the designated area.

\subsubsection{Training Data Collection}

We collect \dataTraj{} teleoperated training trajectories
totaling \dataHours{} hours across the five task categories.
\Cref{tab:dataset_statistics} summarizes the trajectory
counts, recording durations, platforms, and end effectors.
To evaluate generalization to unseen target objects and target
motion, we deliberately restrict \textit{Breaking}
demonstrations to pressing a stationary green sphere along
fixed downward paths, without horizontal rotation of the
backhoe arm.

\begin{table}[!htbp]
    \centering
    \small
    \setlength{\tabcolsep}{3pt}
    \caption{
    Task statistics and hardware configurations of \dataName{}.
    Superscripts denote platforms: E, excavator; A, backhoe arm.
    }
    \label{tab:dataset_statistics}
    \begin{tabular}{@{}lrrcl@{}}
        \toprule
        Task & Traj. & Hours & Stages & End eff. \\
        \midrule
        \textit{Grasping}\textsuperscript{E}
        & 5,560 & 64.61 & 3 & Grapple \\
        \textit{Breaking}\textsuperscript{A}
        & 22,536 & 126.10 & 1 & Breaker \\
        \textit{Truck Loading}\textsuperscript{E}
        & 1,183 & 52.22 & 3 & Bucket \\
        \textit{SandExcavation}\textsuperscript{A}
        & 8,083 & 79.40 & 3 & Bucket \\
        \textit{Grading}\textsuperscript{E}
        & 870 & 18.62 & 2 & Bucket \\
        \midrule
        Total & 38,232 & 340.95 & -- & -- \\
        \bottomrule
    \end{tabular}
\end{table}

\subsubsection{Test Set Construction and Evaluation}

We evaluate \textit{Grasping} through
\textit{Grasping (Single Object)} and
\textit{Grasping (Multiple Objects)}.
Both require placing the designated can in a basket, while
the latter additionally requires selecting it from visually
similar candidates.
The \textit{Breaking} evaluation includes tasks with unseen
target objects, multiple-object scenes, and targets moved
during execution.
The three sand manipulation tasks evaluate completion of
their designated spatial goals.

All evaluations in this benchmark are conducted in physical
sandbox setups, with success assessed by human evaluators.
Each evaluation task in \cref{tab:real_world} is tested
for 30 trials per method.
We report success rates at each execution stage.
The first stage includes all trials, while each subsequent
stage includes only trials that succeeded at the preceding
stage.
For each evaluation task $t$, let $n_{t,k}$ denote the number
of eligible trials for stage $k$, and $m_{t,k}$ the number
that succeed at that stage.
The stage-wise success rate is
\begin{align*}
    \widehat{\mathrm{SR}}_{t,k}
    = \frac{m_{t,k}}{n_{t,k}}.
\end{align*}
We report N/A when $n_{t,k}=0$.

\subsection{Simulation Benchmark}

We evaluate \JouleBrian{} on
LIBERO-Plus~\cite{liberoplus} and
RoboCasa365~\cite{robocasa365}, using task success rate (\%)
as the evaluation metric.
LIBERO-Plus evaluates robustness across seven perturbation
categories.
We focus on the \textit{Spatial}, \textit{Object}, and
\textit{Goal} suites, whose simpler task structures help limit
the influence of coordinating multiple manipulation goals
on overall success, enabling a more direct assessment of
robustness across the seven perturbation categories.

For LIBERO-Plus, we train \JouleBrian{} exclusively on the
original LIBERO demonstrations, without using LIBERO-Plus
perturbation training data.
For RoboCasa365, we train it exclusively on the RoboCasa365
training set.
No additional embodied datasets, including \dataName{},
are used to pretrain or train \JouleBrian{} in either experiment.

\subsection{Baselines}

For real-world experiments, we compare \JouleBrian{} with
two vision-language-action models,
OpenVLA-OFT~\cite{kim2025fine} and
GR00T N1.5~\cite{nvidia2025groot}, and the world-action model
DreamZero~\cite{ye2026worldactionmodelszeroshot}.
Each baseline is fine-tuned separately for each evaluated
platform--end-effector configuration using the corresponding
training data from \dataName{}.

For simulation experiments, we use WorldVLA~\cite{cen2025worldvla} on LIBERO-Plus and
GigaWorld-Policy 0.1~\cite{ni2026gigaworld} on RoboCasa365 since the official results of  DreamZero are unavailable.
We also compare against OpenVLA-OFT on both benchmarks
and GR00T N1.5 on RoboCasa365.
Simulation baselines come from official reports and leaderboards.

\subsection{Implementation Details}
We initialize the image and action modules from
Qwen-Image-2.1~\cite{qwen2026image21} and
Wan2.2-Fun-5B-InP~\cite{wan22fun5binp}, respectively,
and adapt both with LoRA.
Implementation details are provided in \cref{sec:implementation_details}.

\section{Results}
\subsection{Real-World Results}

\JouleBrian{} more reliably grounds reference-specified goals
among similar objects and within regions lacking a discrete
target object (\cref{tab:real_world}).
Its performance is comparable to the baselines on
\textit{Grasping (Single Object)}, while its advantage emerges
on \textit{Grasping (Multiple Objects)}.
Baseline failures concentrate in the initial grasping stage,
consistent with difficulty selecting the referenced can
among visually similar candidates.
The advantage extends to \textit{Truck Loading}, where baseline
failures predominantly occur during the initial excavation
stage, whose target is a sand region rather than a discrete
object.
GR00T N1.5 and DreamZero perform well in the subsequent loading
stage among trials that successfully complete excavation.

\JouleBrian{} also generalizes beyond the target and motion
patterns represented in its demonstrations.
In \textit{Breaking}, training is deliberately restricted to
fixed downward presses on a stationary green sphere, without
horizontal rotation of the backhoe arm.
Given the corresponding reference images, the trained model
successfully presses unseen target objects and tracks and
presses targets moved during execution.
All three baselines show reduced success on both unseen
objects and moving targets.
This transfer is achieved without external embodied
pretraining, despite the narrow object and motion variation
in the \textit{Breaking} demonstrations.

\JouleBrian{} further coordinates local operations to complete
goals spanning an entire target region.
In \textit{Grading}, it completes \textit{press} and
\textit{sweeping} and progresses across the designated area.
GR00T N1.5 and DreamZero can execute a local grading operation
but repeatedly process the same patch, while OpenVLA-OFT fails
to complete a single operation.
Only \JouleBrian{} completes the designated-area task,
demonstrating sustained spatial progress beyond a local
grading operation.

\subsection{Simulation Results}

\JouleBrian{} outperforms the compared baselines on
LIBERO-Plus \textit{Object} and RoboCasa365 \textit{Atomic-Seen},
achieving success rates of 75.0\% and 52.3\%, respectively
(\cref{tab:libero_plus_robocasa}).
On LIBERO-Plus, its advantage spans perturbations to robot
initial states, camera viewpoints, object layouts, and language
instructions.
These results demonstrate generalization across changes in
robot initialization, visual observation, and task specification.
The gains are achieved without perturbation-specific training
or external embodied pretraining.
The advantage over WorldVLA, which likewise uses no external
embodied pretraining, further demonstrates stronger transfer
from the original LIBERO demonstrations.

The background texture gap to OpenVLA-OFT is consistent with
our deliberate restriction to the original LIBERO training data.
We do not introduce additional embodied datasets to expand
background diversity and support learning invariance to
task-irrelevant textures.
The same setting is also shared by WorldVLA which exhibits a more pronounced weakness under background changes.

\begin{table}[t]
\centering
\caption{Real-world success rates (\%) on \dataName{}. Bold: highest result
in each row. ``--'': unavailable results.}
\label{tab:real_world}
\footnotesize
\setlength{\tabcolsep}{3pt}
\begin{tabular*}{\columnwidth}{@{\extracolsep{\fill}}lrrrr@{}}
\toprule
Tasks / Metric & \shortstack[r]{OpenVLA-OFT} & \shortstack[r]{GR00T N1.5}& DreamZero & Ours \\
\midrule
\multicolumn{5}{@{}l}{\textit{Grasping (Single Object)}} \\
stage 1 Grasp     & 33.3 & 26.7           & 43.3           & \textbf{46.7} \\
stage 2 Transfer  & 90.0 & \textbf{100.0} & \textbf{100.0} & 85.7 \\
stage 3 Placement & 77.8 & \textbf{100.0} & \textbf{100.0} & \textbf{100.0} \\
Overall   & 23.3 & 26.7           & \textbf{43.3}  & 40.0 \\
\addlinespace
\multicolumn{5}{@{}l}{\textit{Grasping (Multiple Objects)}} \\
stage 1 Grasp     & 3.3            & 23.3           & 3.3 & \textbf{66.7} \\
stage 2 Transfer  & \textbf{100.0} & \textbf{100.0} & 0.0 & \textbf{100.0} \\
stage 3 Placement & 0.0            & 85.7           & --  & \textbf{95.0} \\
Overall   & 0.0            & 20.0           & 0.0 & \textbf{63.3} \\
\midrule
\multicolumn{5}{@{}l}{\textit{Breaking}} \\
Standard            & 70.0 & 20.0 & 56.7 & \textbf{100.0} \\
Unseen Targets      & 50.0 & 6.7  & 46.7 & \textbf{93.3} \\
Target Displacement & 20.0 & 10.0 & 33.3 & \textbf{93.3} \\
Multiple Targets    & 86.7 & 36.7 & 20.0 & \textbf{100.0} \\
\midrule
\multicolumn{5}{@{}l}{\textit{Truck Loading}} \\
stage 1 Excavation & 0.0 & 23.3           & 53.3           & \textbf{96.7} \\
stage 2 Transfer   & --  & 28.6           & \textbf{100.0} & \textbf{100.0} \\
stage 3 Loading    & --  & \textbf{100.0} & \textbf{100.0} & 82.8 \\
Overall    & 0.0 & 6.7            & 53.3           & \textbf{80.0} \\
\midrule
\multicolumn{5}{@{}l}{\textit{Sand Excavation}} \\
stage 1 Excavation & \textbf{78.3} & 25.0 & 0.0 & 70.0 \\
stage 2 Transfer   & 0.0           & 6.7  & --  & \textbf{66.7} \\
stage 3 Release    & --            & 0.0  & --  & \textbf{89.3} \\
Overall    & 0.0           & 0.0  & 0.0 & \textbf{40.0} \\
\midrule
\multicolumn{5}{@{}l}{\textit{Grading}} \\
stage 1 Press & 0.0 & 83.3 & \textbf{100.0} & \textbf{100.0} \\
stage 2 Sweeping      & --  & 0.0  & 0.0           & \textbf{100.0} \\
\bottomrule
\end{tabular*}
\end{table}

\begin{table}[t]
\centering
\caption{Success rates (\%) on LIBERO-Plus and RoboCasa365
\textit{Atomic-Seen}.
``Extra robot data'' denotes robot data beyond original LIBERO
or RoboCasa365 used for training or pretraining.
Bold: best per metric; ``--'': unreported.}
\label{tab:libero_plus_robocasa}
\footnotesize
\setlength{\tabcolsep}{2pt}
\begin{tabular*}{\columnwidth}{@{\extracolsep{\fill}}lccccc@{}}
\toprule
Metric
& \shortstack{OpenVLA-\\OFT}
& WorldVLA
& \shortstack{GR00T\\N1.5}
& \shortstack{GigaWorld-\\Policy 0.1}
& Ours \\
\midrule
Extra robot data     & Yes           & No   & Yes  & Yes   & No \\
\midrule
\multicolumn{6}{@{}l}{\textit{LIBERO-Plus}} \\
Robot initial state  & 30.2          & 33.8 & --   & --   & \textbf{55.7} \\
Background texture   & \textbf{95.8} & 22.5 & --   & --   & 61.9 \\
Camera viewpoint     & 63.1          & 0.1  & --   & --   & \textbf{67.5} \\
Sensor noise         & \textbf{81.3} & 14.4 & --   & --   & 80.4 \\
Object layout        & 74.9          & 49.0 & --   & --   & \textbf{85.2} \\
Lighting             & \textbf{88.6} & 51.5 & --   & --   & 85.7 \\
Language instruction & 77.6          & 48.6 & --   & --   & \textbf{87.9} \\
Overall success rate  & 71.2          & 31.0 & --   & --   & \textbf{75.0} \\
\midrule
\multicolumn{6}{@{}l}{\textit{RoboCasa365}} \\
Atomic-Seen          & --            & --   & 50.7 & 44.4 & \textbf{52.3} \\
\bottomrule
\end{tabular*}
\end{table}

\subsection{Ablations}

We ablate three components of \JouleBrian{} on the real-world benchmark. Specifically, we remove the \flex, \actionTrend{}, and \goalState{} one at a time as in \Cref{tab:excavation_ablation}. 
Without \flex{}, the entire video is retimed to match the final-frame
goal, while actions retain their nominal timing, causing temporal
misalignment.
The video therefore advances ahead of the corresponding actions,
creating a temporal mismatch that disrupts execution.
Action-trend representations and goal-state information offer limited benefits when task stages are visually distinguishable, but become critical in complex tasks such as \textit{Sand Excavation,} where ambiguous observations hinder stage recognition and action selection.

\begin{table}[t]
    \centering
    \footnotesize
    \caption{Ablation results across six tasks.
    All values are success rates (\%).
    Avg. denotes the equally weighted average. ``--'': not evaluated, as stages are not distinguished.}
    \label{tab:excavation_ablation}
    \setlength{\tabcolsep}{3pt}

    \resizebox{\columnwidth}{!}{%
    \begin{tabular}{@{}lcccc@{}}
        \toprule
        Task
        & \shortstack{\JouleBrian{}\\(Full)}
        & \shortstack{w/o temporally\\elastic buffer}
        & \shortstack{w/o stage\\action trend}
        & \shortstack{w/o\\goal-state} \\
        \midrule
        \shortstack[l]{\textit{Grasping(Single Object)}}
        & \textbf{40.0} & 0.0 & 0.0 & 36.7 \\[3pt]

        \shortstack[l]{\textit{Grasping (Multiple Objects)}}
        & \textbf{63.3} & 0.0 & 3.3 & 58.0 \\[3pt]

        \textit{Breaking (One Stage)}
        & \textbf{96.7} & 93.3 & 91.7 & -- \\[3pt]

        \textit{Truck Loading}
        & \textbf{83.3} & 0.0 & 63.3 & 79.2 \\[3pt]

        \textit{Sand Excavation}
        & \textbf{40.0} & 0.0 & 0.0 & \textbf{40.0} \\[3pt]

        \textit{Grading}
        & \textbf{100.0} & \textbf{100.0} & 60.0 & 66.6 \\

        \midrule
        Avg.
        & \textbf{70.6} & 32.2 & 36.4 & -- \\
        \bottomrule
    \end{tabular}%
    }
\end{table}

%% file: sec/conclusion.tex
\section{Conclusion}
We present a suite of complementary components for
language-underspecified embodied tasks: the \JouleBrian{}
framework, the \dataName{} dataset, and a hardware toolkit
comprising robotic platforms, sandbox environments, and
data-collection devices.
Together, these contributions provide a practical foundation
for research and development in academia and industry,
helping extend embodied intelligence from language-specified
tasks to tasks guided by visual references.
A remaining limitation is that our study has not yet explored
large-scale embodied pretraining.
A promising next step is to scale up embodied data collection
across diverse tasks, environments, and robotic platforms, with particular emphasis on the diversity of visual references. Such data could support the development of a general-purpose reference-to-action WAM foundation model capable of handling increasingly complex tasks.